# Samanvaya: Word-Grouping for Indian Languages

**Karthika Nhayakkat[*1], Shubhangi Agarwal[*2†], Chaitali Dangarikar[2], Pramit Bhattacharya[4]**
**Hrishikesh Terdalkar[‡3], Ganesh Ramakrishnan[‡1], Arnab Bhattacharya[‡2]**
**Annarao Kulkarni[5], Ramamurthy S[2], Chethana K L[2]**
[1]Dept. of CSE, IIT Bombay, [2]Dept. of CSE, IIT Kanpur,
[3]LTRC, IIIT Hyderabad, [4]BITS Pilani, Hyderabad Campus [5]CDAC, Bengaluru,

## Abstract

The same linguistic and semantic content can take very different surface forms across Indian languages, especially between isolating, fusional and agglutinative languages. A unit expressed as one space-separated word in one language may span several words in another, which makes cross-lingual representation and comparison inconsistent. Prior work on tokenizer unfairness has largely measured token-count disparities. We argue that fair comparison requires a more linguistically grounded unit. Building on the Samanvaya interlingua framework, we refine the concept of semantically cohesive word grouping, in which orthographic tokens that function together as a single linguistic unit are joined on the basis of syntactic dependency, grammatical function and semantic unity rather than surface adjacency. We present a refined word-group categorisation with detailed rules and examples, a linguistically grounded prompting framework for Indic word grouping developed with language experts for Hindi language. We also benchmark gemma4:31b-cloud on this task. On Hindi, the model achieves a precision of 0.93 and a recall of 0.90 over all groups, and 0.83 precision and 0.89 recall on multiword groups, suggesting that LLMs can produce high-quality word groupings that need only modest expert correction.

## 1 Introduction

### 1.1 Word Grouping

The surface forms or representation of the same linguistic and semantic information varies substantially across Indian languages, especially across the languages with different morphological profiles like isolating, fusional and agglutinative languages. A semantically or grammatically cohesive unit expressed as a single space-separated word in one language may be represented as multiple such words in another. Such differences in the representation may introduce inconsistencies when linguistic information is represented or compared across languages. To address this issue, and to bring in a better uniformity in representations, Dangarikar et al. (2024) introduced the concept of a semantically cohesive word grouping for Indian languages.

Grouping is the process of combining two or more orthographic tokens that function together as a single linguistic unit for morphological and grammatical annotation. Grouping is based on syntactic dependency, grammatical function, and semantic unity, and not merely on surface adjacency. Tokens that retain independent syntactic or semantic functions are not grouped. In this paper, we extend this concept of word grouping with more refined and detailed definition, rules and examples for various Indian languages.

We use *gemma4-31b-cloud* to generate the word grouped sentences, using the detailed prompt engineered by our team involving language experts for Hindi language. The data thus generated, is verified and corrected wherever necessary, by respective language experts.

The following are our contributions in the paper.

1. We present a refined categorization of word groups.
2. We propose a linguistically grounded framework for prompting methodology for Indic word grouping.
3. A systematic benchmarking of an LLM.

## 2 Related Work

### 2.1 Text Chunking vs word-grouping

*Chunking* is an important preprocessing step in several NLP tasks, and is considered especially useful as a precursor for dependency parsing task (Abney, 2022). Other downstream tasks for which chunking plays an important role include Named Entity

[*]Equal Contribution
[†]Currently at Google
[‡]Equal Contribution

Recognition (Zhou and Su, 2002), information extraction (Dong et al., 2023), etc. Works on machine learning-based text chunking have been around for several decades (Church, 1988; Ramshaw and Marcus, 1999). Most of these works are based on English or related languages, and the most widely adopted granularity for chunking a sentence is phrases (noun and verb phrases). Bharati et al. (1991) showed that the concept of phrasal chunks is not natural for Indian languages and the necessity for *Local word-grouping (LWG)* instead. We extend the concept of LWG by defining a word-group to be the smallest indivisible, semantically complete and meaningful unit of a sentence expressing a single linguistic function (known in Indian linguistic tradition as “ēkārthībhāva” and “sāmarthya”). The concept of Multi-Word Expressions (Otani et al., 2020) aligns with the word-grouping approach discussed in Section 3. This concept is even more pronounced in the Paninian Grammatical concept of a ‘pada’ as emphasised by Bharati et al. (2015) and Dangarikar et al. (2024).

## 2.2 Tokenization Unfairness

Petrov et al. (2024) and Ahia et al. (2023) give a detailed comparison of various popular language models and their tokenizers, and they provide insight into the resulting unfairness between languages. The general conclusion made by them is that, the existing tokenizers are very biased towards English, followed by other high-resourced Latin script-based languages, whereas a large number Asian and African based languages are highly fragmented. This bias, arising from the tokenizers, causes unfairness towards such highly fragmented languages in terms of the cost and efficiency of models/, cost of API usage, etc. These studies show that cost of GPT4 API usage for some languages can go upto 15 times the cost incurred for English for the same content. The above mentioned works perform a very detailed investigation of the tokenizers, and attribute the unfairness to other languages in terms of cost and efficiency on the quality of the tokenization process. We believe that a simple comparison of the number of tokens associated with different languages, for the same content may not be sufficient to obtain a comprehensive understanding of unfairness and bias between languages. We propose the necessity towards a deeper linguistic level understanding of the languages, to bring about a balance between the languages. In general, we refer to a space-separated unit of a sentence as ’word’.

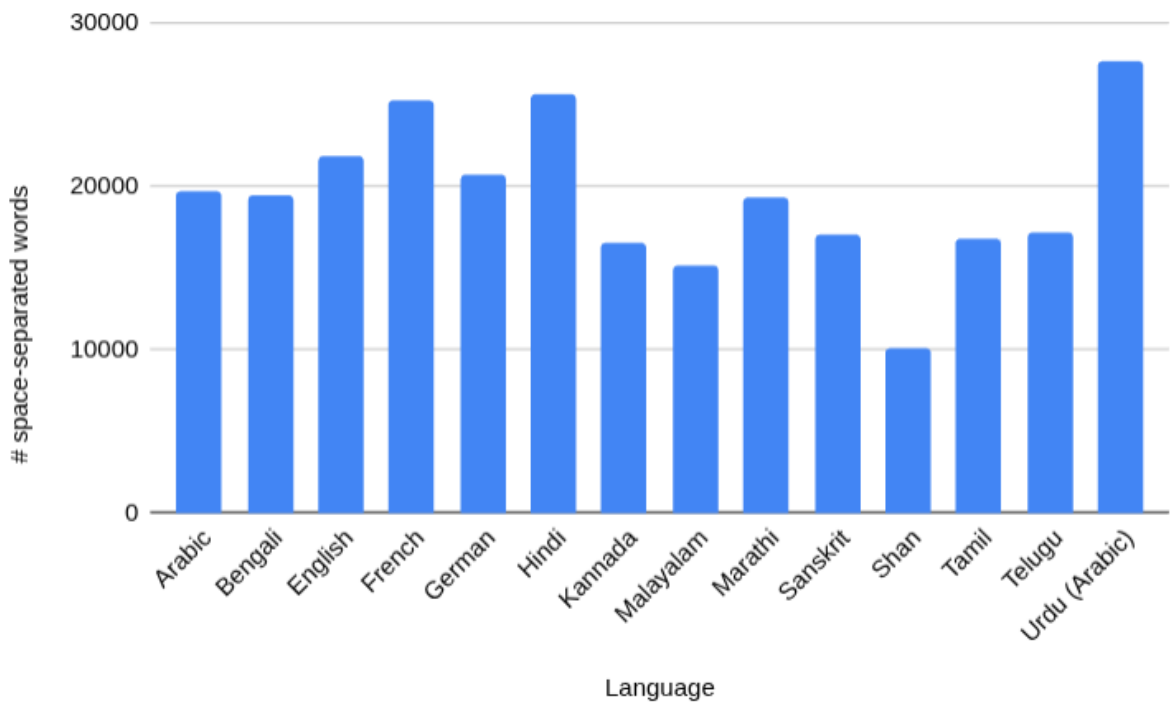

Figure 1: Number of space-separated words present in the parallel sentences of a subset of languages in Flores 200 devtest data

Figure 1 shows the total number of words in the parallel sentences of a subset of languages from a widely used dataset viz., Flores200. We can notice the imbalance in the number of words in different languages, that is used to convey the same content. Some prior works like Das and Choudhury (2004) and Agrawal (2007) have used word chunks as a unit.

# 3 Methodology

The grouping methodology identifies tokens that function together as a single linguistic unit. The rules are based on the grammatical function, the syntactic relation, and the lexical or semantic unity. The following six rules are proposed.

## 3.1 Grouping principles

We define six grouping rules for Hindi. Tokens are grouped when they form a closely related grammatical, lexical, or semantic unit. The mere adjacency does not constitute a basis for grouping.

1. **Noun+Postposition Marker:** A noun or pronoun followed by a postposition is grouped, as the postposition marks its grammatical relation. *The postposition specifies the grammatical relation of the nominal.* Examples: राम_ने खाना खाया। सीता_को बुलाओ। Negative example: लाल घर (adjective and noun are not grouped).

2. **Verb Groups:** Main verb and its auxiliary verb or verbs are grouped, as they together form the verbal expression. *Together they express a single verbal predicate and its TAM/aspectual information.* Examples: वह

जा_रहा_है। राम खाना खा_चुका_है। Negative example: यहाँ आकर खाओ। A converb and a finite verb are not grouped.

3. **Negation-Verb Groups:** नहीं or न is grouped with the verb group when it negates the predicate verb. *Negation forms part of the verbal expression.* Examples: राम नहीं_गया। झूठ न_बोलो। Negative example: आज नहीं, कल जायेंगे।| Here नहीं modifies आज and is not grouped with the verb.

4. **Grouping focus markers:** Description: An emphasis/focus marker such as ही or भी is grouped with the constituent it modifies. *The marker contributes focus or emphasis to that constituent.* Example: राम_ही आया। / मैंने उसे_ही बुलाया। Negative: मेहनत करोगे तो जीतोगे - Here तो functions as a conditional connective and connects the two clauses; therefore, it is not grouped with either verb.

5. **Named Entities:** Multiple tokens forming a single proper name are grouped, as they jointly identify one entity. *They jointly identify one entity.* Examples: नई_दिल्ली, उत्तर_प्रदेश, महात्मा_गांधी, दिल्ली_विश्वविद्यालय. Negative: दिल्ली का विश्वविद्यालय - a compositional phrase, not a named entity.

6. **Numbers and units of measurements:** A number and its unit of measurement are grouped, as they together express a single quantity. *Together they denote a single quantity.* Examples: पाँच_किलो चावल। दस_मीटर कपड़ा। तीन_लीटर पानी। Negative example: तीन लड़के - numeral and noun, not a measurement expression.

## 4 Experiments and Results

We use *gemma4-31b-cloud* to generate the word grouped sentences, using the detailed prompt engineered by our team involving language experts (Refer Appendix A.1 for complete prompt). The data thus generated, is verified and corrected wherever necessary, by language experts.

Table 1 presents the statistics and results for the LLM’s word grouping predictions, obtained by comparing its predictions against human annotations.

Table 1a presents the data statistics. For each sentence, word groups identified by the expert annotations are treated as gold groups, while those generated by the LLM are the predicted groups. A predicted group is considered a match only when it exactly corresponds to a gold group. Let $G$ denote the set of word groups as annotated by the the experts, $P$ denotes the set of predicted word groups, and $M = G \cap P$ denotes the set of word groups that are common to the sets, i.e., the matching word groups. We compute precision and recall as Precision $= |M|/|P|$ and Recall $= |M|/|G|$. For instance, the LLM marks $168$ ($P$) word groups. Out of these, $139$ ($M$) exactly match the word groups in the expert annotated golden data ($G$). Thus, with $168$ predicted word groups and $139$ matching groups, the precision is $139/168 \approx 0.83$, while with $156$ expert annotated word groups, the recall is $139/156 \approx 0.89$.

Good precision and recall show the capability of LLMs to perform the task of word grouping, with requirement of a modest expert corrections where necessary.

## 5 Conclusions

In this work, we present a refined framework for linguistically grounded word grouping in Indian languages, based on grammatical function, syntactic dependency, and semantic unity. Through detailed categorization, language-specific prompting, and expert validation, we establish a systematic approach to identifying cohesive linguistic units. Our experiments demonstrate that LLMs can perform word grouping with high precision and recall, requiring only modest expert corrections. The resulting multilingual dataset provides a foundation for more consistent linguistic representation and fairer cross-lingual NLP evaluation.

Table 1: Word grouping statistics and evaluation results.

(a) Input and gold statistics

| Language | Word Group by | # Sentences | # Spaces in input (P+N) | Gold underscore (P) | Gold spaces (N) |
| --- | --- | --- | --- | --- | --- |
| Hindi | Expert | 116 | 758 | 183 | 460 |
| | LLM | 116 | 758 | 203 | 440 |

(b) Group-level evaluation

| | All Tokens | | | | Groups with ‘_’ | | | |
| --- | --- | --- | --- | --- | --- | --- | --- | --- |
| | **Total Groups** | **Matching Groups** | **Precision** | **Recall** | **Total Groups** | **Matching Groups** | **Precision** | **Recall** |
| **Gold** | 576 | – | – | – | 156 | – | – | – |
| **LLM** | 556 | 516 | 0.93 | 0.90 | 168 | 139 | 0.83 | 0.89 |

# A Appendix

## A.1 LLM Prompts

Following is the detailed prompt used to automatically generate the word grouping for Hindi.

## Word Grouping Prompt (Hindi)

Think of yourself as a Hindi Grammarian. You have to mark word groups in the Hindi text provided. A group is marked by replacing white space separator between words with an underscore. As a guide, a description and an example is given for words which are to be grouped.

1. **Noun+Postposition Marker:** Noun are grouped with their postpositions or case markers using an underscore. For instance:

| Marker Rule | Example | Original Form | Grouped Form |
| --- | --- | --- | --- |
| से | Group with previous word | घर से | घर_से |
| में | Group with previous word | स्कूल में | स्कूल_में |
| का/के/की/को | Group with previous word | राम का/के/की/को | राम_का/के/की/को |
| जी | Group with previous word | राम जी | राम_जी |
| के लिए | Group as के_लिए | मदद के लिए | मदद_के_लिए |
| पर | Group with previous word | मेज पर | मेज_पर |
| वाला/वाली/वाले | Group with previous word | पढ़ने वाला/वाली/वाले | पढ़ने_वाला/वाली/वाले |
| ने | Group with previous word | राम ने | राम_ने |
| द्वारा | Group with previous word | वाल्मीकि द्वारा | वाल्मीकि_द्वारा |
| के बाद | Group only के with previous word | घटना के बाद | घटना_के बाद |
| के साथ | Group only के with previous word | दोस्त के साथ | दोस्त_के साथ |
| के दौरान | Group only के with previous word | खेल के दौरान | खेल_के दौरान |
| के बीच | Group only के with previous word | दोस्तों के बीच | दोस्तों_के बीच |
| के खिलाफ़ | Group only के with previous word | नियम के खिलाफ़ | नियम_के खिलाफ़ |
| के प्रति | Group only के with previous word | सम्मान के प्रति | सम्मान_के प्रति |
| की ओर | Group only की with previous word | घर की ओर | घर_की ओर |
| बारे में | Group as बारे_में | खबर के बारे में | खबर_के बारे_में |
| के मुताबिक़ | Group only के with previous word | नियम के मुताबिक़ | नियम_के मुताबिक़ |
| के तहत | Group only के with previous word | क़ानून के तहत | क़ानून_के तहत |
| ओर से | Group as ओर_से | समिति की ओर से | समिति_की ओर_से |
| के कारण | Group only के with previous word | बारिश के कारण | बारिश_के कारण |
| ने भी | Group noun, inflectional suffix and भी | राम ने भी | राम_ने_भी |
| में ही | Group noun, inflectional suffix and ही | घर में ही | घर_में_ही |
| हाल ही में | Group noun, ही, and inflectional suffix | हाल ही में | हाल_ही_में |

# Word Grouping Prompt (Hindi) continued

**2. Verb groups:** Combine main verbs + auxiliaries + modals + infinitives + negations fully connected by underscores. Infinitive forms with suffixes like ”ना” (e.g., करना) are grouped with the main verb or preceding verb part. For instance:

| Verb Combination | Rule | Example | Grouped Form |
| --- | --- | --- | --- |
| गई/जायेगी | Group with main verb | लिखी गई/जायेगी, की गई/जायेगी | लिखी_गई/जायेगी, की_गई/जायेगी |
| दी | Group with main verb | कर दी | कर_दी |
| है | Group with main verb | पढ़ रहा है | पढ़_रहा_है |
| था | Group with main verb | गया था | गया_था |
| रहे हैं | Group with main verb | पढ़ रहे हैं | पढ़_रहे_हैं |
| कर/दे दिया | Group with main verb | कर/दे दिया | कर/दे_दिया |
| (जा/कर/सकते...), रहा/रही/रहे, हो/है/हैं | Group all components | जा रहा है | जा_रहा_है |
| बात करनी है/थी/होगी | Group all components | बात करनी है | बात_करनी_है |
| किया जाना | Group with auxiliary | किया जाना | किया_जाना |
| Verb+सकना | Group with modal | कर सकता | कर_सकता |
| कर दी थी | Group all components | कर दी थी | कर_दी_थी |
| लिया | Group with main verb | ले लिया | ले_लिया |
| Verb + आ/या/ते गया/हुआ | Group all components | खा लिया गया | खा_लिया_गया |
| Verb + होना | Group with auxiliary | हो गया | हो_गया |
| कर दिया | Group with auxiliary | कर दिया था | कर_दिया_था |
| हो गई | Group with main verb | हो गई | हो_गई |
| Verb + ना चाहिए | Group with modal | करना चाहिए | करना_चाहिए |
| Verb + ना चाहिए | Group with modal | होनी चाहिए | होनी_चाहिए |
| Verb + ती है | Group with modal, but do not group adverbs with verbs | कम होने लगती है | कम होने_लगती_है |
| Verb + करना | Group with modal | सम्मिलित करना | सम्मिलित_करना |
| Verb + जाएं | Group with modal | मुकर जाएं | मुकर_जाएं |
| Verb + दें | Group with modal | मिला दें | मिला_दें |
| Verb + नहीं थी/है | Group with modal | नहीं थी | नहीं_थी |

3. **Negation-Verb Grouping Rules:** Negation should be grouped only with the verb phrase it negates, not with nouns or pronouns acting as agents or other dependency roles. Nouns or pronouns serving as agents or other major sentence arguments remain separate and are not grouped with the negation or verb. Group the negation word with the verb or verb phrase (including auxiliaries and modals) that it negates using underscore. If a noun or pronoun precedes the negated verb phrase, it remains ungrouped and separate from the negation-verb group. For instance:

| Example | Grouped Form |
| --- | --- |
| शोभा नहीं देता | शोभा_नहीं_देता |
| हम नहीं जा रहे हैं | हम नहीं_जा_रहे_हैं |
| वह खाना नहीं खाएगा | वह खाना नहीं_खाएगा |
| बच्चे ने काम नहीं किया | बच्चे_ने काम_नहीं_किया |

## Word Grouping Prompt (Hindi) continued

**4. Precise Rules for Grouping emphasis markers:** Emphasis words can be grouped with the related word if it forms a fixed phrase or acts closely together. For instance:

| Marker | Rule | Example | Grouped Form |
| --- | --- | --- | --- |
| भी | Group with the modified noun, pronoun, or temporal expression if it forms a fixed phrase | अब भी, मैं भी | अब_भी, मैं_भी |
| ही | Group with the emphasized word or phrase, but do not group ही with the next argument in non-verb cases | आकर ही जाना, वह ही सही | आकर_ही जाना, वह_ही सही |
| तो | Group emphasis marker with the relevant verbal argument or phrase | मुझे तो | मुझे_तो |

5. **Named Entities as Semantic Units:** Treat Named Entities (NE) as a single semantic unit and group all component words together using underscores. All continuous tokens forming a NE should be connected with underscores to ensure semantic completeness. If postpositions or case markers belong directly to the NE, they are included inside the grouped unit. Acronyms are treated as single units. For instance:

| Rule | Example | Grouped Form |
| --- | --- | --- |
| Name of person grouped as a single unit | महाराजा रणजीत सिंह | महाराजा_रणजीत_सिंह |
| Group organization or author with postposition | वाल्मीकि द्वारा | वाल्मीकि_द्वारा |
| Acronyms treated as single tokens | सी.आई.सी. | सी.आई.सी. |
| Temporal named entities grouped as one unit | मार्च 2022 | मार्च_2022 |
| Organizations grouped as a single entity | भारत सरकार | भारत_सरकार |
| Technical terms or institution names grouped as one unit | एफ.टी.आई.आई. | एफ.टी.आई.आई. |
| Multi-word locations treated as a single entity | पन्ना राष्ट्रीय उद्यान | पन्ना_राष्ट्रीय_उद्यान |
| Multi-word locations grouped as a single entity | नई दिल्ली | नई_दिल्ली |

6. **Grouping Number and Unit:** Always group the unit of measure together with its preceding number using an underscore. For compound units consisting of multiple words, group all parts with underscores between words after the number. This applies to all kinds of Hindi units, whether traditional, regional or metric. Decimal or fractional numbers must also be grouped with their units using underscores. Grouping should only be done for standard units, which cannot be used in a sentence without numbers. For instance:

| Example | Grouped Form |
| --- | --- |
| 1835 ई. के | 1835_ई._के |
| ५० ग्राम | ५०_ग्राम |
| १० कि.ग्रा. | १०_कि.ग्रा. |
| २ टन | २_टन |
| ५ लीटर | ५_लीटर |
| २०० मि.ली. | २००_मि.ली. |
| ४० तोला | ४०_तोला |
| १ छटांक | १_छटांक |
| ३ सेर | ३_सेर |
| १ पाव | १_पाव |
| १ मन/मण | १_मण |
| २० मीटर | २०_मीटर |

# Word Grouping Prompt (Hindi) continued

| Example | Grouped Form |
| --- | --- |
| १५ से.मी. | १५_से.मी. |
| २४ इंच | २४_इंच |
| ५ गज | ५_गज |
| २ बीघा | २_बीघा |
| १ एकड़ | १_एकड़ |
| १० वर्ग_मीटर | १०_वर्ग_मीटर |
| १०० वर्ग_फीट | १००_वर्ग_फीट |
| ६० सेकंड | ६०_सेकंड |
| ९० मिनट | ९०_मिनट |
| ३ घंटा | ३_घंटा |
| २ दिन | २_दिन |

7. **Phrases:** Adjectival, adverbial and possessive phrases are not to be grouped.

8. **General rule:** Every word appearing in the input must also appear in the output. Each sentence should be processed independently. The only permitted transformation is replacing a whitespace characters between words with underscore (_) to form word groups. No other additions, deletions, substitutions, reordering, or character modifications are allowed.

Following are some example sentence groupings.
Input sentence 1: रमेश ने ज्योति के कानों में फुसफुसाया कि तुम ही मेरी रानी हो।
Output sentence 1: रमेश_ने ज्योति_के कानों_में फुसफुसाया कि तुम_ही मेरी रानी हो।
Input sentence 2: माँ ने लिखा है, “ज़रूरी काम है, तुरंत निकलकर आओ।”
Output sentence 2: माँ_ने लिखा_है, “ज़रूरी काम है, तुरंत निकलकर आओ।”
Input sentence 3: मास्टर जी ने बच्चे से कहा, “सावधान रहो।”
Output sentence 3: मास्टर_जी_ने बच्चे_से कहा, “सावधान रहो।”
Input sentence 4: जानकी ने कहा, “मुझे मेरे हाल पर छोड़ दीजिए।”
Output sentence 4: जानकी_ने कहा, “मुझे मेरे हाल_पर छोड़_दीजिए।”
Input sentence 5: आइसक्रीम खानी है, ऐसी इच्छा हो रही है।
Output sentence 5: आइसक्रीम खानी_है, ऐसी इच्छा हो_रही_है।

When given a hindi sentence, your task is to mark the word groups for each sentence based on the above mentioned rules. Return only the desired output without any explanation or any other text.